\documentclass[letterpaper, 10 pt, conference]{ieeeconf}
\IEEEoverridecommandlockouts
\usepackage{cite}
\usepackage{amsmath,amssymb,amsfonts}
\usepackage{algorithmic}
\usepackage{graphicx}
\usepackage{flafter} % prevent floats from appearing before they are defined
\usepackage{textcomp}
\usepackage{xcolor}
\usepackage{glossaries}
\usepackage{booktabs}
\usepackage{hyperref}
\usepackage{cleveref}
\usepackage{todonotes}
\usepackage{subcaption}
\usepackage[font=small]{caption}
\usepackage{siunitx}
\usepackage{bbm}
\usepackage{cuted}
\usepackage{tikz}
\usepackage{adjustbox}
\usepackage{makecell}
\usepackage[normalem]{ulem}   % normalem: keeps \emph as italics, not underline
\usepackage{comment}
\usepackage{tabularx}
\usepackage{eso-pic}
\newcommand{\noticeyear}{2026} 
\newcolumntype{C}{>{\centering\arraybackslash}X}
\let\labelindent\relax
\usepackage[inline]{enumitem}
\def\BibTeX{{\rm B\kern-.05em{\sc i\kern-.025em b}\kern-.08em
    T\kern-.1667em\lower.7ex\hbox{E}\kern-.125emX}}

\usepackage{tikz}
 
\newcommand{\sd}[1]{\,$^{\pm#1}$}

\newif\ifdiff
\ifdefined\clean\difffalse\fi   % ...or override from the command line

\makeatletter
\ifdiff
  \long\def\rev#1{{\color{blue}#1}}
  \long\def\revdel#1{{\color{red}\sout{#1}}}
  \newenvironment{revblock}{\color{blue}}{}
  \includecomment{revdelblock}
\else
  \long\def\rev#1{#1}
  \long\def\revdel#1{}
  
  \excludecomment{revdelblock}
\fi
\makeatother

\ifdiff
  \newcommand{\revfigbox}[2]{% #1 = color, #2 = graphic
    \setlength{\fboxsep}{4pt}\setlength{\fboxrule}{1.2pt}%
    \fcolorbox{#1}{white}{%
      \begin{minipage}{\dimexpr\linewidth-2\fboxsep-2\fboxrule\relax}#2\end{minipage}}}
  \newcommand{\NEWFIG}{{\color{blue}\bfseries[NEW FIGURE]~}}

\else
  \newcommand{\revfigbox}[2]{#2}
  \newcommand{\NEWFIG}{}

\fi

\ifdiff
  \newcommand{\NEWTAB}{{\color{blue}\bfseries[NEW TABLE]~}}
\else
  \newcommand{\NEWTAB}{}
\fi

\definecolor{path1}{HTML}{FEB043}
\definecolor{path2}{HTML}{000000}
\definecolor{path3}{HTML}{999999}
\definecolor{path4}{HTML}{FF0000}
\definecolor{path5}{HTML}{7EA6E0}
\definecolor{path6}{HTML}{A680B8}

\newacronym{llm}{LLM}{Large Language Model}
\newacronym{vlm}{VLM}{Vision Language Model}
\newacronym{vla}{VLA}{Vision Language Action}
\newacronym{rag}{RAG}{Retrieval Augmented Generation}
\newacronym{lora}{LoRA}{Low Rank Adaptation}
\newacronym{mpc}{MPC}{Model Predictive Controller}
\newacronym{rmse}{RMSE}{Root Mean Square Error}
\newacronym{hmi}{HMI}{Human Machine Interaction}
\newacronym{ads}{ADS}{Autonomous Driving Systems}
\newacronym{ml}{ML}{Machine Learning}
\newacronym{nn}{NN}{Neural Network}
\newacronym{rl}{RL}{Reinforcement Learning}
\newacronym{ai}{AI}{Artificial Intelligence}
\newacronym{obc}{OBC}{OnBoard Computer}
\newacronym{gpu}{GPU}{Graphics Processing Unit}
\newacronym{cpu}{CPU}{Central Processing Unit}
\newacronym{ram}{RAM}{Random Access Memory}
\newacronym{ros}{ROS}{Robot Operating System}
\newacronym{peft}{PEFT}{Parameter Efficient Fine-Tuning}
\newacronym{cot}{CoT}{Chain of Thought}
\newacronym{sft}{SFT}{Supervised Fine-Tuning}
\newacronym{gp}{GP}{Gaussian Process}
\newacronym{lidar}{LiDAR}{Light Detection and Ranging}
\newacronym{ftg}{FTG}{Follow-The-Gap}
\newacronym{fsd}{FSD}{Formula Student Driverless}
\newacronym{iac}{IAC}{Indy Autonomous Challenge}
\newacronym{sota}{SotA}{State of the Art}
\newacronym{map}{MAP}{Model- and Acceleration-based Pursuit}
\newacronym{dtr}{DTR}{Delaunay Triangulation-based Racing}
\newacronym{dwa}{DWA}{Dynamic Window Approach}
\newacronym{erpm}{ERPM}{Electric Revolutions Per Minute}
\newacronym{imu}{IMU}{Inertial Measurement Unit}
\newacronym{rrt}{RRT}{Rapidly exploring Random Tree}
\newacronym{prm}{PRM}{Probabilistic Roadmap}
\newacronym{trg}{TRG}{Traversal-Risk Graph}
\newacronym{pct}{PCT}{Point Cloud Tomography}
\newacronym{ttrg}{TTRG}{Tomographic Traversal-Risk Graph}
\newacronym{slam}{SLAM}{Simultaneous Localization and Mapping}
\newacronym{pca}{PCA}{Principal Component Analysis}

\begin{document}

% ---- RA-L accepted-version notices (first page only) ----
  % year of publication

\AddToShipoutPictureBG*{%
  % Top: acceptance notice
  \AtPageUpperLeft{%
    \put(\LenToUnit{0.5\paperwidth},\LenToUnit{-2cm}){\makebox[0pt]{%
      \parbox[b][0.5cm][c]{\paperwidth}{%
        \centering\fontsize{12}{14}\selectfont\color{gray!50}
        This paper has been accepted for publication in\\
        IEEE Robotics and Automation Letters (RA-L).}}}}%
  % Bottom: IEEE copyright notice
  \AtPageLowerLeft{%
    \raisebox{25pt}{\makebox[\paperwidth]{%
      \begin{minipage}{0.95\paperwidth}
        \centering\fontsize{10}{11}\selectfont\color{gray!50}
        \copyright~\noticeyear\ IEEE. Personal use of this material is permitted.
        Permission from IEEE must be obtained for all other uses, in any current or future media,
        including reprinting/republishing this material for advertising or promotional purposes,
        creating new collective works, for resale or redistribution to servers or lists,
        or reuse of any copyrighted component of this work in other works.
      \end{minipage}}}}%
}
% ---------------------------------------------------------

\title{\textbf{TTRG-Planner: A Robust Multi-Story Global Path Planner}}

% \author{Author names omitted for double blind review}
% \author{Liam Boyle*, Davide Plozza*, Luca Tognoni, Maurice Brunner, Tommaso Polonelli, Michele Magno
% }

\author{Liam Boyle*, Davide Plozza*, Luca Tognoni, Maurice Brunner, Tommaso Polonelli, Michele Magno \vspace{-8mm}
\thanks{Liam Boyle, Davide Plozza, Luca Tognoni, Maurice Brunner, Tommaso Polonelli, Michele Magno are associated with the Center for Project-Based Learning, D-ITET, ETH Zurich. This work was supported by the European Union’s Horizon Europe research and innovation programme under Grant Agreement No. 101235536 (RADIANCE).}
\thanks{\emph{* Contributed equally to this work. (Corresponding author: Liam Boyle.)}}
}

% \author{\IEEEauthorblockN{1\textsuperscript{st} Luca Tognoni}
% \IEEEauthorblockA{\textit{Center for Project Based Learning} \\
% \textit{ETH Zurich}\\
% Zurich, Switzerland \\
% ltognoni@ethz.ch}
% \and
% \IEEEauthorblockA{\textit{Center for Project Based Learning} \\
% \textit{ETH Zurich}\\
% Zurich, Switzerland \\
% ltognoni@ethz.ch}
% \and
% \IEEEauthorblockA{\textit{Center for Project Based Learning} \\
% \textit{ETH Zurich}\\
% Zurich, Switzerland \\
% ltognoni@ethz.ch}
% \and
% \and
% \and

\maketitle

\begin{abstract}
    Effective global planning using only onboard sensors is essential for autonomous robots operating in large-scale, multi-story environments, particularly in areas too hazardous for humans. \revdel{However, generating reliable paths in these spaces remains challenging, as onboard sensors and \gls{slam} systems often produce noisy, unstructured 3D point clouds that degrade existing planning algorithms.}\rev{However, existing multi-story planners remain limited in their ability to operate directly on raw onboard \gls{slam} point clouds without manual cleanup, a requirement for autonomous operation in these settings.} To address this, we propose the \gls{ttrg}-planner, which combines point cloud tomography with a robust sampling-based framework. By automatically slicing point clouds into elevation layers and connecting them via a traversal risk graph, our approach enables direct global planning across multiple floors. \rev{We validate the TTRG-planner against SotA baselines in simulation in both rough terrain and multi-level environments. In noise-free settings, the proposed method is able to match the best baseline at success rates $\ge97\%$, and critically, TTRG maintains success rates of $>70\%$ in noisy point clouds where existing methods fail completely.} \revdel{We validate the TTRG-planner in simulation across diverse challenges, such as unstructured terrain and confined spaces. In noise-free settings, our method achieves an 80–100\% success rate, comparable to SotA baselines, and critically, TTRG maintains success rates above 80\% in noisy point clouds where existing methods fail completely.} \revdel{Finally, real-world evaluations demonstrate its ability to handle noisy, \gls{slam}-generated point clouds, paving the way for robust multi-story navigation using exclusively onboard sensing capabilities, such as LiDARs, depth cameras, and IMUs.}
    \rev{Finally, real-world evaluations demonstrate multi-floor planning and execution on point clouds built by an onboard \gls{slam} system, using exclusively onboard sensing, such as LiDARs, depth cameras, and IMUs.}
    Project website: \url{https://eth-pbl.github.io/TTRG-Planner/}.
\end{abstract}

% \begin{IEEEkeywords}
% Global Planning, Traversability, Quadruped Robots
% \end{IEEEkeywords}

\section{Introduction}
Recent advances in quadruped locomotion have begun to extend the operational envelope of legged robots beyond planar surfaces, enabling deployment across complex three-dimensional terrains \cite{quad_rl_review_3, hoeller2024anymal, plozza2025robust}.
As a result, quadrupeds are increasingly being considered for applications such as industrial inspection and monitoring \cite{gehring2021anymal} and search and rescue missions \cite{solmaz2024robust}. These application domains require robust global navigation systems capable of planning feasible, long-horizon paths in complex, multi-story structures while respecting the robot's physical constraints and locomotion capabilities.

\begin{figure}[!t]
    \centering
    % Crop ~20% from the left edge
    \includegraphics[width=\linewidth,trim=4cm 0 0 0, clip]{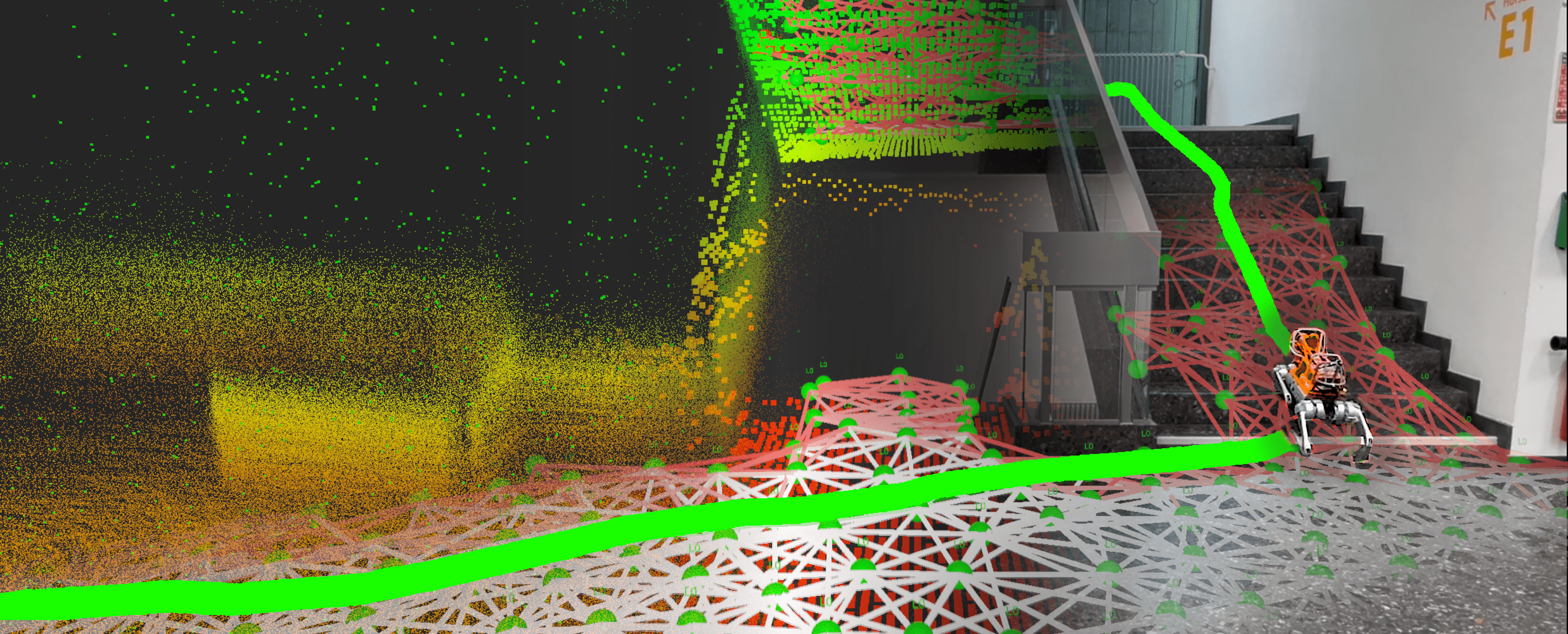}
    \caption{Graphical overview of the proposed \gls{ttrg}-planner. A multi-level elevation map is constructed by slicing the point cloud into multiple layers. A sampling-based graph is built on top of these layers, enabling path planning across multiple levels of the environment. The left side of the figure displays the point cloud map representation used as input to the planner. In the middle, the planning Graph is shown, where nodes (green dots) are connected by edges with varying traversal cost (white to red). On the right, the robot is depicted executing the path (green line).}
    \label{fig:graphical_abstract}
\end{figure}

A fundamental requirement in these hazardous or unexplored environments, where human entry is restricted, is the ability to navigate solely using data collected from onboard sensors (e.g., IMUs, cameras, LiDARs), ensuring reliable operation without external infrastructure \cite{tranzatto2022cerberus}. \revdel{Onboard 3D \gls{slam} systems reconstruct point clouds from these measurements, but motion-induced noise and sensing limitations \cite{slam_tiozzo} often render them too unstructured for direct planning.}\rev{Onboard 3D \gls{slam} systems reconstruct point clouds from these measurements. Autonomous operation requires multi-story planning directly from these maps, without manual cleanup to address noise and sensing artifacts \cite{slam_tiozzo}.} While 2.5D elevation maps \cite{miki2022elevation} are well suited for traversability estimation in legged robots, they cannot represent multi-story structures or overhangs. 
In contrast, voxel-based representations can represent full 3D environments \cite{dang2020graph, zhang2025efficient}, but do not directly provide traversable support surfaces for ground-robot planning \cite{oh2022travel, zhang2025efficient}.
Recently, point cloud tomograms have been proposed to bridge this gap by combining the traversability-aware structure of 2.5D maps with multi-level connectivity \cite{yang2024pct}.

Reliable global planning in harsh environments also requires traversability estimation that remains effective on noisy maps.
Although learning-based approaches \cite{wellhausen2023artplanner} are promising, they typically require platform-specific training data and may need retraining when the robot geometry or locomotion policy changes. Lee et al. \cite{lee2025trg} addressed this with a purely geometric graph-sampling strategy, but its reliance on 2.5D elevation maps limits its use in multi-story environments.

To overcome these limitations, we introduce the \acrfull{ttrg} planner, a purely geometric, sampling-based framework for global path planning in complex multi-level environments. By integrating point cloud tomography \cite{yang2024pct} with traversal risk graphs \cite{lee2025trg}, our approach achieves multi-level navigability on noisy point clouds collected using \gls{lidar}, depth camera, and \gls{imu} sensors onboard the robot. In simulation, it achieves success rates of \revdel{80-100\%}\rev{$>97\%$} on noise-free maps, comparable to \gls{sota} methods, and maintains \revdel{an over 80\%}\rev{$>70\%$} success rate when planning on noisy point clouds where baselines fail completely. Furthermore, it is the only evaluated method that successfully planned on real multi-story point clouds reconstructed by an onboard \gls{slam} system.

The key contributions of this work are as follows:

\begin{enumerate}[label=(\roman*),font=\itshape]
    \item \revdel{We introduce the \gls{ttrg} planner, integrating point cloud tomography with a traversal-risk graph to achieve robust navigation across multi-story environments.}\rev{We introduce the \gls{ttrg} planner, a global planner that uses tomograms to represent fully 3D environments and constructs traversal-risk graphs on top of them for noise-robust path planning in multi-level environments.}
    
    \item \revdel{We propose key algorithmic enhancements, including a noise-resilient histogram-binning mechanism for tomogram generation, and an extended TRG formulation that embeds maximum-slope and obstacle clearance constraints.}\rev{We propose a histogram-binning ground-height estimator that makes tomogram construction robust to outliers, and extend the TRG edge model with a maximum-slope constraint and an obstacle clearance cost that yield safer paths.}

    \item \revdel{Extensive validation against three \gls{sota} planners demonstrates that \gls{ttrg} achieves comparable success rates (80-100\%) in noise-free environments. Crucially, it maintains $>80\%$ success when applying artificial noise to point clouds, whereas the baseline drops to 0\%. We further prove its practical viability on a real quadruped robot using in-situ \gls{slam} point clouds.}\rev{Validation against three \gls{sota} planners shows \gls{ttrg} matches the best baseline in noise-free settings ($\geq 97\%$) and retains $>70\%$ on perturbed multi-story point clouds where \gls{pct} drops to $0\%$. We further demonstrate viability on a real quadruped in two buildings, where \gls{pct} cannot plan at all.}
\end{enumerate}

\section{Related Work}

Robot navigation is commonly divided into global planning, which computes a long-horizon path on a static map, and local planning, which performs short-horizon refinements and obstacle avoidance using real-time sensor data \cite{cai2020mobile}.
While recent advances in learning-based local planning have substantially improved reactive navigation \cite{rudin2022advanced, lee2024learning, zhang2024resilient, stamatopoulou2024dippest}, this work focuses on the global planning component.
For ground robots in complex terrain, global planning depends on the environment representation, traversability model, and path planning algorithm.

\subsection{Environment Representation \& Traversability Estimation}

The output of most 3D \gls{slam} systems is a point cloud \cite{10161425}. Although geometrically rich, point clouds are unstructured and therefore difficult to use directly for planning \cite{liu2015robotic}.
A more structured alternative is to reconstruct a triangular mesh \cite{putz2021continuous} \revdel{, but obtaining meshes from noisy onboard sensor data remains challenging, especially in complex environments \cite{zhu2024mesh}.}
\rev{GaitMesh \cite{brandao2020gaitmesh} builds controller-aware navigation meshes for fast long-range planning and gait selection in multi-story environments, but depends on a sufficiently clean reconstructed surface. Its authors report that sensor noise can narrow passages, requiring an under-approximated robot radius or prior point-cloud cleaning; robust reconstruction from noisy onboard data remains challenging \cite{zhu2024mesh}.}

For ground robots, the most common terrain representation is the 2.5D elevation map, which stores a single height value for each grid cell \cite{miki2022elevation}.
It is well-suited to traversability-aware planning, since traversability can be estimated from geometric terrain features such as slope and roughness \cite{wermelinger2016navigation, lee2025trg} or learned motion-cost models \cite{yang2021real, wellhausen2023artplanner}.
However, this single-height representation cannot capture multi-level structures such as overhangs or separate floors.
\rev{Exosense \cite{wang2025exosense} constructs a reusable multi-story terrain representation by attaching elevation submaps to a semantic pose graph and fusing them by room. However, the graph encodes odometry and loop closures rather than traversable transitions, and no global planner is defined over the representation.}

In contrast, voxel-based representations can represent full 3D environments \cite{dang2020graph, zhang2025efficient}. However, for ground robots that navigate on support surfaces, planning on such representations typically requires first extracting traversable ground \cite{oh2022travel} or traversable planes \cite{zhang2025efficient}.

A promising hybrid approach was proposed by Yang et al. \cite{yang2024pct}, who slice a point cloud into a stack of elevation maps, referred to as a tomogram. This preserves the traversability-aware structure of 2.5D maps while enabling planning in multi-level environments. However, because it uses localized minimum and maximum points to define layer boundaries, single noise outliers can artificially shrink clearances and exaggerate gradients, leading to overly conservative traversability estimates.

\subsection{Global Path Planning Algorithms}

\revdel{Once an environment representation and traversability model are defined, a path must be found.} Sampling-based planners, such as \gls{prm} \cite{kavraki2002prm} and \gls{rrt} \cite{lavalle2001rrt} and their optimal variants \cite{karaman2011prm*}, are widely used because they can efficiently explore large and complex search spaces without exhaustive search over the full map. 
\revdel{For legged robots, controller-aware navigation meshes have also been proposed for long-range planning in multi-layer environments \cite{brandao2020gaitmesh}.}
For unstructured terrain, Lee et al. \cite{lee2025trg} proposed \gls{trg}-Planner, which constructs a Traversal Risk Graph on a 2.5D elevation map for safe and efficient planning.

\revdel{Building on these ideas, the proposed \gls{ttrg}-Planner combines graph-based traversability-aware planning with point cloud tomography to enable robust global planning in multi-level environments from noisy, onboard \gls{slam} maps.}
\rev{The proposed \gls{ttrg}-Planner instead builds its tomogram and graph directly from a \gls{slam} point cloud, without mesh reconstruction or plane segmentation. Sampling across adjacent layers overcomes \gls{trg}'s restriction to a single elevation surface and provides multi-story connectivity. Compared with \gls{pct}, histogram-based layer boundaries replace outlier-sensitive extrema, while continuous terrain and clearance costs and an explicit slope constraint reduce sensitivity to local map artifacts.}

\begin{figure}[th]
    \centering
    \includegraphics[width=\linewidth]{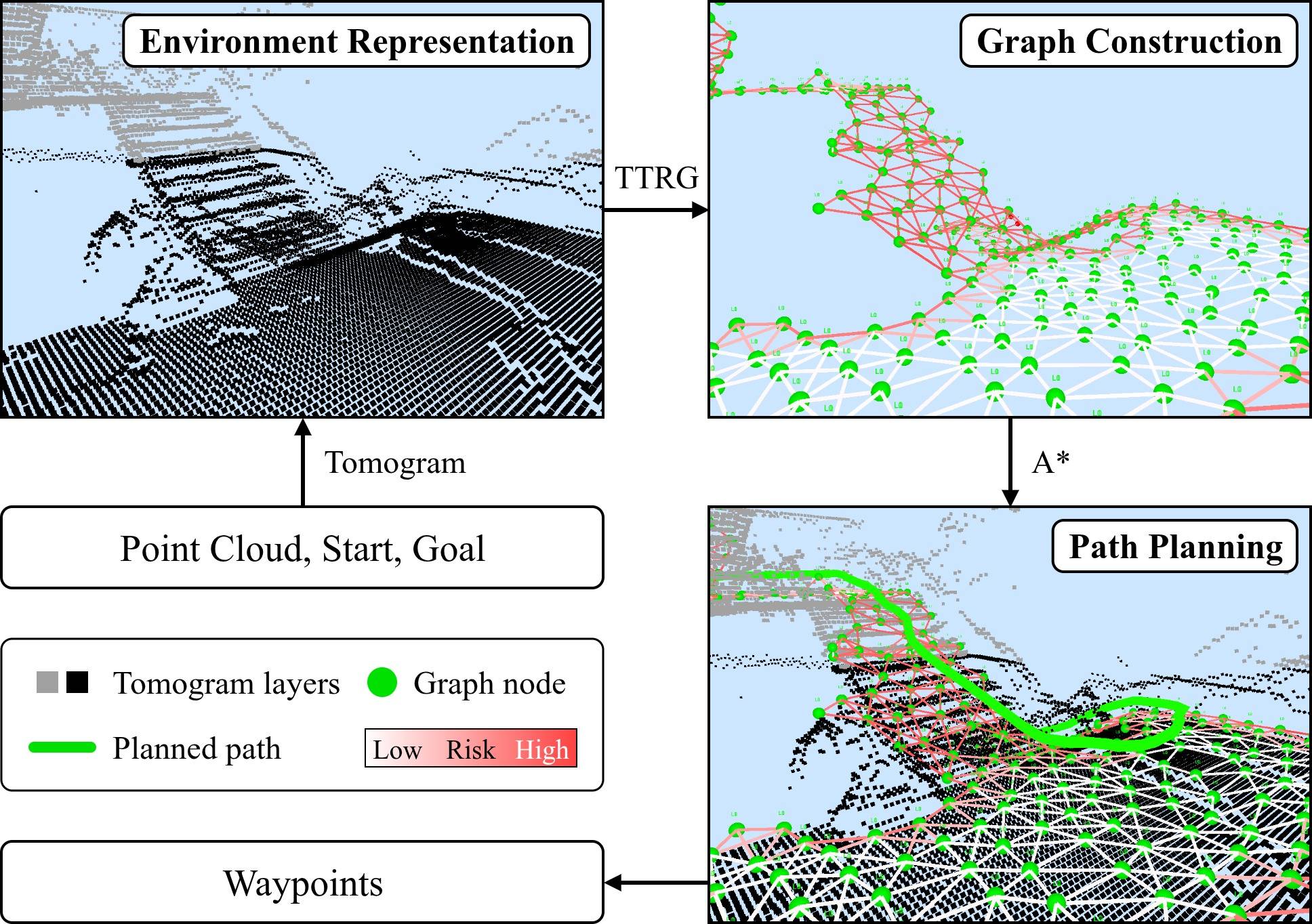}
    \caption{Flowchart of the \gls{ttrg} planning pipeline.}
    \label{fig:ttrg_flowchart}
\end{figure}
\section{Methods} 

The proposed \gls{ttrg}-planner consists of three modules (\cref{fig:ttrg_flowchart}): tomogram generation from a raw point cloud, graph construction, and path planning. Crucially, the tomogram and graph are persistent; after the initial run, subsequent replanning reuses these pre-computed structures to generate paths to new goals with minimal computational latency.

\subsection{Environment Representation} \label{sec:methods_env}

We build upon the \gls{pct}-planner approach \cite{yang2024pct}, which slices a point cloud horizontally to create a stack of elevation maps representing multiple height layers of the environment, i.e. a tomogram. We refer the reader to \cite{yang2024pct} for a detailed explanation of how the tomogram is created.

In the original PCT method, the distance to the ground of each cell in the slice is selected as the topmost point in the point cloud when projecting downward from the slicing plane in each cell. While this is a sensible choice for point clouds with very little noise, it is highly susceptible to outliers, as a single noisy point can raise the estimated ground height and make an entire region untraversable.

\begin{figure}[h]
    \centering
    \includegraphics[trim={0 15 0 19},clip,width=\linewidth]{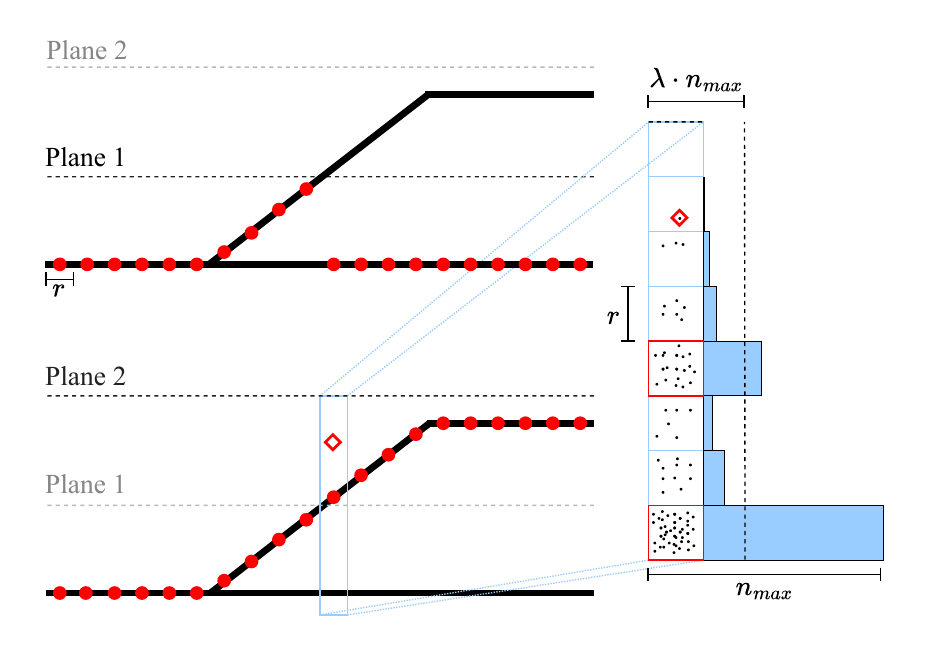}
    \caption{Outlier filtering via histogram binning. Points are aggregated into vertical bins (blue);  The floor elevation is determined by the top point (red circles) of the highest bin satisfying the density threshold $n_{i}\ge\lambda\cdot n_{max}$ (red bins). Our method selects a robust elevation (red circle), whereas the original method \cite{yang2024pct} is susceptible to noisy outliers (red diamond).}
    \label{fig:tomogram_explain}
\end{figure}
We propose a simple but robust alternative based on histogram binning, which is visualized in \cref{fig:tomogram_explain}. For each cell \( (i, j) \) at slice \( k \), we collect the subset of points below the slicing plane:

\begin{equation}
\mathcal{P}_{k,i,j} = \left\{ p \in \mathcal{P} \ \middle| \ 
\begin{aligned}
&x(p) \in \text{cell} (i, j), \\
&z(p) \in [z_k - d_s, z_k]
\end{aligned}
\right\},
\end{equation}

where $z_k$ is the height of the slicing plane $S_k$, $z(p)$ denotes the height of point $p$, and $d_s$ is the vertical distance between slicing planes. These points are binned into a vertical histogram $H = \{ h_0, h_1, \ldots, h_M \}$ with a bin size equal to the resolution of the elevation map grid $\Delta h = r$. Let $n_i$ denote the number of points in bin $h_i$, and define $n_{\text{max}} = \max_i( n_i )$. We consider all bins satisfying $n_i \geq \lambda \cdot n_{\text{max}}$ as valid floor candidates. \rev{As a rule of thumb, higher $\lambda$ rejects outliers more strictly and can be used when point density is consistent across surfaces, while lower values avoid discarding valid points in sparsely sampled regions.}

The final elevation value for this grid cell is set as the maximum height among the points in the highest valid bin. In cases where no points are present ($\mathcal{P}_{k,i,j} = \emptyset$), the cell inherits the elevation value calculated for the corresponding cell in the slice below ($k-1$). This inheritance mechanism ensures vertical continuity and creates the overlapping regions between slices necessary for their subsequent connection. As shown in \cref{sec:results_real_world}, this approach significantly reduces the influence of outliers and noisy points while maintaining compatibility with efficient, GPU-based computation.

\subsection{Graph Construction}
\rev{As shown in \cref{sec:results_noise}, the per-cell traversability estimation on a dense tomogram of PCT is very susceptible to noise in the underlying point cloud. This motivates us to construct a traversal risk graph on top of the tomogram representation for more robust traversability estimation, allowing us to connect traversal graphs across fully 3D environments.}\revdel{This leads us to construct the \acrfull{ttrg} as a multi-layer extension of the \acrshort{trg} introduced by Lee et al.~\cite{lee2025trg}. Unlike the original method, which operates on a single-layer elevation map, our approach leverages the tomogram's layered structure to connect nodes across multiple height levels, thereby enabling planning in fully 3D environments.} While the general principles of graph construction and edge cost assignment follow the original \gls{trg}~\cite{lee2025trg} formulation, adaptations are required to account for the multi-layer nature of the environment. In addition, we introduce several extensions to the graph structure, including an explicit maximum-slope constraint and a new cost term that promotes safer and more natural paths.

In the following, we describe the modifications and extensions that enable graph construction across multiple levels of a tomogram. The resulting \gls{ttrg} is defined as \( \mathbf{G} = (\mathbf{V}, \mathbf{E}) \), where \( \mathbf{V} \) is the set of nodes and \( \mathbf{E} \) is the set of edges. Each node \( \mathbf{v}_i = (\mathbf{p}_i, L_i, E_i) \in \mathbf{V} \) represents a potential stance location for the robot, where:
\begin{itemize}
    \item \( \mathbf{p}_i \in \mathbb{R}^3 \) is the 3D position of the node,
    \item \( L_i \in \{0, \ldots, N-1\} \) is the tomogram layer index, and
    \item \( E_i \subseteq \mathbf{E} \) is the set of edges connected to \( \mathbf{v}_i \).
\end{itemize}

\paragraph{Graph Initialization}
The graph is initialized at the robot's current position. Let \( \mathbf{p}_{\text{ref}} \in \mathbb{R}^3 \) denote the robot's position, and let \( (i, j) \) be the corresponding grid cell in the tomogram. The reference layer \( L_{\text{ref}} \) is selected as the closest tomogram slice to the robot’s vertical position:
The initial node \( \mathbf{V}_{\text{ref}} \) is placed at the position of \( \mathbf{e}_{L_{\text{ref}}, i, j} \) and added to the graph as the starting point.

\paragraph{Nodes Sampling}
To ensure vertical connectivity, the sample set for a reference node $\mathbf{V}_{\text{ref}}$ at grid position $(i, j)$ is extended to include valid elevation points from the same coordinates in adjacent layers $L_{\text{ref} \pm 1}$. This bridges tomogram slices by connecting nodes representing the same terrain feature across multiple layers.

\paragraph{Node Validity}
Because there is a potential for obstacles that may not be visible in the current layer but are present in the one above, we extend the local neighborhood of points used to verify geometric stability to also include points from the layer above:

% Define conditions first
\begin{equation}
\mathcal{E}_{\mathrm{local}}
= \left\{
\begin{array}{l}
\mathbf{e}_{k,i,j} \;|\;
\| \mathbf{p}_{\mathrm{sample}}^{xy} - \mathbf{e}_{k,i,j}^{xy} \| \le r_{\mathrm{robot}} \;s.t\\
k = L_{\mathrm{ref}}, \quad\text{or}\\
k = L_{\mathrm{ref}}+1 \ \wedge\ |e_{k,i,j}^z - p_{\mathrm{sample}}^z| \le d_s
\end{array}
\right\}
\label{eq:e-local}
\end{equation}
In \cref{eq:e-local}, $\mathbf{e}_{k,i,j} \in \mathbb{R}^3$ is the elevation point in grid cell $(i,j)$ at layer $k$, and $(\cdot)^{xy}$ denotes its horizontal projection. The neighborhood includes points in $L_{\text{ref}}$ within $r_{\text{robot}}$ of the sample $\mathbf{p}_{\text{sample}}$, as well as points in $L_{\text{ref}}+1$ that satisfy the vertical constraint $|e_{k,i,j}^z - p_{\text{sample}}^z| \le d_s$. Using $\mathcal{E}_{\text{local}}$, we evaluate geometric stability by first calculating the local terrain instability $\phi$:

\begin{equation}
\phi = \frac{1}{|\mathcal{E}_{\text{local}}|} \sum_{e \in \mathcal{E}_{\text{local}}}
\mathbb{I} \left\{ \left| e_z - h_{\text{med}} \right| > h_{\text{max}} \right\},
\label{eq:phi}
\end{equation}

where $h_{\text{med}}$ is the median height, $h_{\text{max}}$ is the robot's maximum traversable step height, and $\mathbb{I}\{\cdot\}$ is the indicator function. Finally, the geometric validity $\mathcal{G}(\mathcal{E}_{\text{local}})$ is determined by thresholding $\phi$ with $\theta_h$:

\begin{equation}
\mathcal{G}(\mathcal{E}_{\text{local}}) = \mathbb{I} \left\{ \phi < \theta_h \right\}.
\label{eq:geo-validity}
\end{equation}

A sample is considered stable if $\mathcal{G}(\mathcal{E}_{\text{local}}) = 1$, indicating that the terrain instability remains within the permissible threshold $\theta_h$.

\paragraph{Wiring Edges}
Similar to the validation of nodes, we must first evaluate the validity of an edge before connecting two nodes. The original \gls{trg} method assesses the local terrain along a potential edge by evaluating \cref{eq:geo-validity} at discrete intervals spaced by \( r_{\text{robot}} \). This check verifies both collision-free traversal and the absence of steps larger than \( h_{\text{max}} \). However, this formulation of edge validity has no explicit notion of admissible slopes that a robot can traverse. For this reason, we propose the addition of a \textit{slope constraint}:
\begin{equation}
    \tan^{-1} \left(
    \frac{|\mathbf{p}_i(z) - \mathbf{p}_j(z)|}
         {\|\mathbf{p}_i(x, y) - \mathbf{p}_j(x, y)\|}
    \right) \leq s_{\text{max}}.
\end{equation}
where we compute the slope between the two nodes and ensure it does not exceed the robot’s maximum allowable slope \( s_{\text{max}} \).

\paragraph{Risk Estimation}
The total edge risk combines terrain traversability and obstacle clearance. We adopt the traversal cost \( c_t \) from the original \gls{trg} \cite{lee2025trg}, which evaluates terrain steepness using the gradients of a \gls{pca}-fitted plane along the edge. 

While the node- and edge-validity checking together with the traversal risk ensure the robot can safely and efficiently traverse the environment, this approach produces paths that hug walls or pass uncomfortably close to obstacles.
To prevent this behaviour, we introduce a novel clearance cost \( c_f \) evaluated at the edge center \( \mathbf{p}_{\text{center}} \). This cost ensures natural, centered navigation and comprises two subcomponents: geometric clearance and map sparsity.

\text{Geometric Clearance (\( c_{f,1} \))}: We evaluate geometric stability (\cref{eq:geo-validity}) for expanding radii. Based on the maximum radius for which the region is still valid, we define the geometric clearance cost \( c_{f,1} \) as:

\begin{equation}
c_{f,1} = 
\begin{cases}
0, & \text{if valid for } 3r_{\text{robot}} \\
0.5, & \text{if valid for } 2r_{\text{robot}} \\
1, & \text{if only valid for } r_{\text{robot}} \\
\end{cases}
\end{equation}

\emph{Tomogram Sparsity (\( c_{f,2} \))}: To estimate local map sparsity, we count the number of elevation points in the relevant layer of the tomogram \( N_{\text{obs}} \) within a radius \( r_{\text{exp}} \) around the edge center \( \mathbf{p}_{\text{center}} \). If an edge connects two layers of the tomogram, we calculate \( N_{\text{obs}} \) for both layers and take the larger value. The sparsity cost \( c_{f,2} \) is then computed as
\[
N_{\text{max}} = \frac{\pi \cdot r_{\text{exp}}^2}{r^2}, \quad 
c_{f,2} = 1 - \frac{N_{\text{obs}}}{N_{\text{max}}}.
\]
Here, \( N_{\text{max}} \) approximates the maximum number of elevation points that could be present within \( r_{\text{exp}} \) in a fully dense tomogram layer. \revdel{The two cost terms \( c_{f,1} \) and \( c_{f,2} \) capture different aspects of environmental clearance, geometric feasibility, and map sparsity, so we combine them as $c_f = \min(c_{f,1} + c_{f,2}, 1).$}\rev{The total clearance cost then becomes
\[
c_f = c_{f,1} + c_{f,2}.
\]
}
\emph{Total edge cost:}  
The total risk associated with edge \( e_{ij} \) is the average of the traversal risk \( c_t \) and the free space cost \( c_f \):
\begin{equation} \label{eq:risk}
w_{ij} = \frac{c_t + c_f}{2}.
\end{equation}

\subsection{Path Planning}

After constructing the graph, we use A* search \cite{hart1968astar} to find a path from the robot's current position to the goal. The cost function incorporates both traversal risk and geometric distance, and is defined as follows:

\begin{equation}
\begin{aligned}
g\left(\mathbf{v}_{i+1}\right) &= g\left(\mathbf{v}_{i}\right) + d_{i+1,i} \cdot \left( \gamma w_{i+1,i} + 1 \right), \\
f\left(\mathbf{v}_{i+1}\right) &= g\left(\mathbf{v}_{i+1}\right) + \left\| \mathbf{p}_{i+1} - \mathbf{p}_{\text{goal}} \right\|.
\end{aligned}
\end{equation}

Here, \( g(\mathbf{v}_{i+1}) \) represents the cost accumulated from the start node to the current node \( \mathbf{v}_{i+1} \), factoring in both the Euclidean edge distance \( d_{i+1,i} \) and the traversal risk \( w_{i+1,i} \). The safety factor \( \gamma \) allows tuning the importance of safety over path length. The total estimated cost \( f(\mathbf{v}_{i+1}) \) includes a 3D Euclidean heuristic from the current node to the goal, ensuring efficient and directed search.

\section{\revdel{Experiments}\rev{Experimental Setup}} \label{sec:experiments}
% To evaluate the global planning performance of the proposed \gls{ttrg}-planner, we conducted a series of experiments both in simulation and in the real world. All experiments are conducted using a Unitree Go1 quadruped robot with a proprioceptive locomotion controller trained with an asymmetric actor-critic scheme \cite{dreamwaq} and a pure pursuit controller \cite{coulter1992purepursuit} for tracking the planned path.
% \revdel{To evaluate the global planning performance of the proposed \gls{ttrg}-planner, we conducted a series of experiments both in simulation and in the real world. All experiments are conducted using} \rev{All experiments use} a Unitree Go1 quadruped robot with a proprioceptive locomotion controller trained with an asymmetric actor-critic scheme \cite{dreamwaq}\rev{. To ensure a fair comparison during path execution, the same pure-pursuit controller \cite{coulter1992purepursuit} is used to track the planned path across all evaluated planners.} \revdel{and a pure pursuit controller \cite{coulter1992purepursuit} for tracking the planned path.}

To evaluate the global planning performance of the proposed \gls{ttrg}-planner, we \revdel{conducted a series of experiments both in simulation and in the real world}\rev{conduct experiments in two simulated environments and on real point clouds collected onboard the robot in two multi-story buildings}. All experiments \revdel{are conducted}\rev{use} a Unitree Go1 quadruped robot with a proprioceptive locomotion controller trained with an asymmetric actor-critic scheme \cite{dreamwaq}\rev{. To ensure a fair comparison during path execution, the same pure-pursuit controller \cite{coulter1992purepursuit} is used to track the planned path across all evaluated planners. The simulation setup is described below; the real-world mapping procedure is described in \cref{sec:results_real_world}.} \revdel{using a Unitree Go1 quadruped robot with a proprioceptive locomotion controller trained with an asymmetric actor-critic scheme \cite{dreamwaq} and a pure pursuit controller \cite{coulter1992purepursuit} for tracking the planned path.}

\ifdiff
\subsection{\textcolor{red}{\sout{Global Planner Challenges}}}
\label{sec:planner_comparison_noise_free}
\fi
\revdel{To systematically evaluate the capabilities of global planners, we design four distinct challenge maps, each targeting a key planning skill:}

% \rev{To show that the added robustness of the proposed \gls{ttrg}-planner does not come at the cost of general planning ability, we conduct a series of experiments in two different simulated environemts:}

\rev{The two simulated environments are chosen such that each isolates one of the two capabilities \gls{ttrg} is designed to provide:}

\begin{itemize}
    \item \revdel{\textbf{Dotted Plains}} \rev{\textbf{Rough Terrain}}: A large-scale (50x50m), unstructured environment composed of terrain patches with varying roughness and scattered obstacles (see \cref{fig:rough_terrain_noise_free}). This map evaluates scalability, roughness estimation, and general obstacle avoidance.

    \ifdiff
    \item {\color{red}\sout{\textbf{Pinch Point}: A map featuring narrow passages and tight bridges. It tests the planner’s ability to handle confined spaces and its estimation of the minimum traversable surface width.}}
    \fi

    \ifdiff
    \item {\color{red}\sout{\textbf{Gradient Gauntlet}: A sequence of slopes and step heights of increasing difficulty. The shortest path traverses the steepest terrain. The planner must estimate terrain difficulty and choose the shortest path that is still physically feasible for the robot.}}
    \fi

    \ifdiff
    \item {\color{red}\sout{\textbf{Layered Levels}: A two-story environment connected by a staircase. This scenario evaluates the planner’s ability to operate in fully 3D environments and generate valid paths that may overlap in the horizontal plane but are separated vertically across different floors.}}
    \fi

    % \item \rev{\textbf{Multi-Story}: A three-story environment connected by two stairwells, where each stairwell consists of one ramp and one staircase (see \cref{fig:new_levels_noise_free}). This scenario evaluates the planner’s ability to operate in fully 3D environments and generate valid paths that may overlap in the horizontal plane but are separated vertically across different floors.}

    \item \rev{\textbf{Multi-Story}: A three-story environment connected by two stairwells, each consisting of one ramp and one staircase (see \cref{fig:new_levels_noise_free}). This map evaluates planning in fully 3D environments, where valid paths may overlap in the horizontal plane but are separated vertically. One ramp exceeds the robot's maximum walkable slope and must be rejected.}

\end{itemize}

\revdel{We evaluated our}\rev{The} \gls{ttrg}-planner \rev{is evaluated} against three baseline methods---\gls{pct}-planner \cite{yang2024pct}, \gls{trg}-planner \cite{lee2025trg}, and the planner of Wellhausen and Hutter \cite{wellhausen2021rough}, which we will refer to as ART*---across \revdel{the four}\rev{both} simulation maps. Each planner was run 100 times per \revdel{map}\rev{map and condition}. \rev{ART* and \gls{trg} receive as input a 2.5D elevation map covering the entire area, while \gls{pct} and \gls{ttrg} are given a point cloud also covering the whole map.} \revdel{To ensure a fair comparison during path execution, a standard pure-pursuit controller is employed uniformly across all evaluated planning methods.} The specific configuration parameters for the proposed \gls{ttrg}-planner are detailed in \cref{tab:params}. For all other methods, we used the parameters specified in their respective publications, except for the \gls{trg}-planner, for which we used the same graph-specific parameters as used to evaluate the \gls{ttrg}-planner.

\ifdiff
\subsection{\textcolor{red}{\sout{Effect of Noise}}}
\fi
\revdel{Real point clouds, especially those collected onboard a robot, can be very noisy due to shaky robot motion and sensor measurement inaccuracies. To highlight the superior robustness of the proposed \gls{ttrg}-planner to sensor noise compared to PCT \cite{yang2024pct}, the \gls{sota} multi-story planner, we add increasing amounts of zero-mean Gaussian noise to the 3D point cloud of the Layered Levels map by perturbing each point coordinate independently, and compare the traversal success rate of both planners. We compare three different noise levels, low noise ($\sigma=0.01m$), medium noise ($\sigma=0.025m$), and high noise ($\sigma=0.05m$). For each noise level, we create 10 point clouds with different random seeds.} 
% \rev{repeat the experiments from \cref{sec:planner_comparison_noise_free} under artificial noise perturbation. More specifically, we add point-wise zero-mean Gaussian noise (with $\sigma=0.03m$) as well as random outliers (with outlier probability $\rho=1\%$) to the point clouds. Furthermore, we conduct a zero-mean Gaussian noise sweep on the multi-story level with three noise levels ($\sigma=0.01m$, $\sigma=0.03m$, and $\sigma=0.05m$). All experiments are repeated 100 times with different random seeds. }
\ifdiff
\subsection{\textcolor{red}{\sout{Real World Experiments}}}
\fi
\revdel{For the real-world experiments, we construct offline point-cloud maps of the test environment prior to planning. To explicitly demonstrate the \gls{ttrg}-planner's robustness to realistic sensor noise, we generate a robot-sourced map by teleoperating the quadruped through the environment, relying solely on an onboard \gls{lidar} (Livox Mid-360) as well as the Go1's \gls{imu} and processing the data via Cartographer \cite{hess2016carto}, an off-the-shelf \gls{slam} system capable of multi-story mapping. This approach effectively simulates deployments in hazardous or human-restricted environments, such as disaster response in collapsed structures, where relying on human-gathered survey data is infeasible and the system must depend entirely on the robot's own perception.}

\begin{table}[h!]
\centering
\caption{\gls{ttrg}-planner parameters used for the experiments in this work}
\begin{tabular}{l | c c} 
\toprule
Items    & Notations                                   & Values \\
\midrule
Tomogram & $[d_s, r, \lambda]$                         & $[0.5, 0.1, 0.2]$ \\
Graph    & $[n_{sample}, \gamma,  r_{exp}, \theta_h]$  & $[7, 5.0, 0.6. 0.1]$ \\
Robot    & $[r_{robot}, h_{robot}, h_{max}, s_{max}]$  & $[0.3, 0.4, 0.2, 15]$ \\
\bottomrule
\end{tabular}
\label{tab:params}
\end{table}

\section{Results}

\ifdiff
\begin{table*}[t!]
\centering
\revfigbox{red}{%
\color{red}%
\scriptsize
\begin{adjustbox}{max width=\textwidth}
\begin{tabular}{l|cccc|cccc|cccc|cc}
\toprule
& \multicolumn{4}{c|}{\textbf{Dotted Plains}} & \multicolumn{4}{c|}{\textbf{Pinch Point}} & \multicolumn{4}{c|}{\textbf{Gradient Gauntlet}} & \multicolumn{2}{c}{\textbf{Layered Levels}} \\
\textbf{Metric} & \textbf{ART*} & \textbf{PCT} & \textbf{TRG} & \textbf{TTRG} & \textbf{ART*} & \textbf{PCT} & \textbf{TRG} & \textbf{TTRG} & \textbf{ART*} & \textbf{PCT} & \textbf{TRG} & \textbf{TTRG} & \textbf{PCT} & \textbf{TTRG} \\
\midrule
Success Rate (\%) & \textbf{97.0} & \textbf{97.0} & 63.0 & 95.0 & \textbf{100.0} & \textbf{100.0} & \textbf{100.0} & \textbf{100.0} & 3.0 & \textbf{100.0} & 0.0 & \textbf{100.0} & \textbf{100.0} & 82.0 \\
Planning Time (s) & 191.41 & \textbf{0.20} & 65.75 & 26.32 & 181.85 & \textbf{0.35} & 4.98 & 3.37 & 400.95 & \textbf{0.16} & 9.69 & 3.58 & \textbf{0.21} & 2.62 \\
 & \scriptsize{$\pm$49.17} & \scriptsize{$\pm$0.06} & \scriptsize{$\pm$1.56} & \scriptsize{$\pm$0.48} & \scriptsize{$\pm$566.29} & \scriptsize{$\pm$0.11} & \scriptsize{$\pm$1.63} & \scriptsize{$\pm$0.25} & \scriptsize{$\pm$844.15} & \scriptsize{$\pm$0.03} & \scriptsize{$\pm$1.24} & \scriptsize{$\pm$0.62} & \scriptsize{$\pm$0.06} & \scriptsize{$\pm$0.29} \\
Travel Time (s) & 115.11 & 59.71 & \textbf{54.53} & 63.09 & 98.45 & 94.13 & \textbf{92.86} & 97.13 & 22.61 & 57.08 & \textbf{20.07} & 59.27 & \textbf{41.71} & 42.00 \\
 & \scriptsize{$\pm$26.13} & \scriptsize{$\pm$2.80} & \scriptsize{$\pm$14.02} & \scriptsize{$\pm$7.13} & \scriptsize{$\pm$3.99} & \scriptsize{$\pm$0.22} & \scriptsize{$\pm$2.25} & \scriptsize{$\pm$2.78} & \scriptsize{$\pm$8.84} & \scriptsize{$\pm$0.29} & \scriptsize{$\pm$3.25} & \scriptsize{$\pm$1.13} & \scriptsize{$\pm$0.62} & \scriptsize{$\pm$4.11} \\
Path Length (m) & 87.73 & \textbf{48.40} & 48.42 & 52.12 & 78.87 & 73.27 & \textbf{72.28} & 76.51 & 43.63 & 44.36 & \textbf{32.73} & 46.27 & 32.15 & \textbf{31.93} \\
 & \scriptsize{$\pm$17.24} & \scriptsize{$\pm$0.00} & \scriptsize{$\pm$0.37} & \scriptsize{$\pm$1.17} & \scriptsize{$\pm$3.28} & \scriptsize{$\pm$0.01} & \scriptsize{$\pm$0.37} & \scriptsize{$\pm$2.31} & \scriptsize{$\pm$2.57} & \scriptsize{$\pm$0.00} & \scriptsize{$\pm$0.47} & \scriptsize{$\pm$0.66} & \scriptsize{$\pm$0.00} & \scriptsize{$\pm$0.63} \\
\bottomrule
\end{tabular}
\end{adjustbox}
}
\\[4pt]
{\footnotesize\color{red}\textbf{[TABLE REMOVED]} Former Tab.~II: Aggregated performance metrics of all planners across the four simulated maps. The best value per metric in each environment is shown in \textbf{bold}. Results are reported as mean~$\pm$~standard deviation over 100 runs.}
\end{table*}
\fi

\begin{table}[t!]
\centering
\caption{\NEWTAB\rev{Comparison of different path planners on a single level
rough terrain and a multi-story map. Success rate is indicated as \textbf{SR},
planning time as \textbf{PT}, and path length as \textbf{PL}. The best value per
metric in each environment is shown in \textbf{bold}, the second best is
\underline{underlined}; superscripts give the standard deviation. Results are
means over 100 runs. Entries marked n/a are not applicable, as 2.5D elevation
maps cannot represent multi-story structures.}}
\label{tab:metrics_noise_free}
\revfigbox{blue}{%
\ifdiff\color{blue}\fi
\centering
\renewcommand{\arraystretch}{1.1}
\footnotesize
\setlength{\tabcolsep}{3pt}
\begin{adjustbox}{max width=\linewidth}
\begin{tabular}{@{}l ccc @{\hspace{8pt}} ccc@{}}
\toprule
& \multicolumn{3}{c@{\hspace{8pt}}}{\textbf{Rough Terrain}}
& \multicolumn{3}{c@{}}{\textbf{Multi-story}} \\
\cmidrule(r){2-4}\cmidrule{5-7}
\textbf{Method}
& \makecell{SR\\[-2pt]{\tiny\itshape [\%]}}
& \makecell{PT\\[-2pt]{\tiny\itshape [s]}}
& \makecell{PL\\[-2pt]{\tiny\itshape [m]}}
& \makecell{SR\\[-2pt]{\tiny\itshape [\%]}}
& \makecell{PT\\[-2pt]{\tiny\itshape [s]}}
& \makecell{PL\\[-2pt]{\tiny\itshape [m]}} \\
\midrule
ART*                & \underline{97} & 191.4\sd{49.2} & 87.7\sd{17.2}
                    & n/a & n/a & n/a \\
TRG                 & 63 & 65.8\sd{1.6} & \underline{48.4}\sd{0.4}
                    & n/a & n/a & n/a \\
PCT                 & \underline{97} & \textbf{0.2}\sd{0.1} & \underline{48.4}\sd{0.0}
                    & \textbf{100} & \textbf{0.1}\sd{0.1} & \textbf{30.0}\sd{0.0} \\
\midrule
TTRG w/o $c_f$      & 66 & 29.6\sd{0.5} & \textbf{48.3}\sd{0.3}
                    & 58 & 8.4\sd{1.5} & 37.9\sd{2.2} \\
TTRG w/o $s_{\max}$ & \textbf{99} & 29.7\sd{1.9} & 55.6\sd{0.5}
                    & 31 & 8.4\sd{1.3} & \underline{34.1}\sd{1.3} \\
TTRG                & \textbf{99} & \underline{28.5}\sd{0.5} & 55.7\sd{0.5}
                    & \underline{97} & \underline{3.6}\sd{0.6} & \underline{34.1}\sd{1.1} \\
\bottomrule
\end{tabular}
\end{adjustbox}
}
\end{table}

To comprehensively evaluate the proposed \gls{ttrg}-planner, we structure our experiments into three phases. First, we benchmark its performance against three \gls{sota} algorithms \revdel{across a diverse set of simulated environments}\rev{across two different simulated environments, testing planning in both rough terrain as well as fully 3D scenes}. Second, we assess its robustness to sensor noise relative to the \gls{pct}-planner \cite{yang2024pct}—the only \revdel{baseline currently}\rev{of the three baselines} capable of multi-story navigation. Finally, we validate the practical viability of our method by successfully planning and executing paths on in-situ point clouds using a Unitree Go1 quadruped.

\subsection{\revdel{Simulation Results}\rev{Planning Performance on Noise-Free Maps}} \label{sec:sim_results}
In the following, we present a detailed breakdown of the performance of the different planners on the simulation benchmark. The metrics for these experiments are shown in \cref{tab:metrics_noise_free}. For brevity, we refer to the \gls{pct}-, \gls{trg}-, ART*-, and \gls{ttrg}-planners as \gls{pct}, \gls{trg}, ART*, and \gls{ttrg}, respectively throughout the following sections.

\begin{figure}[h]
    \centering
    \revfigbox{blue}{\includegraphics[width=\linewidth]{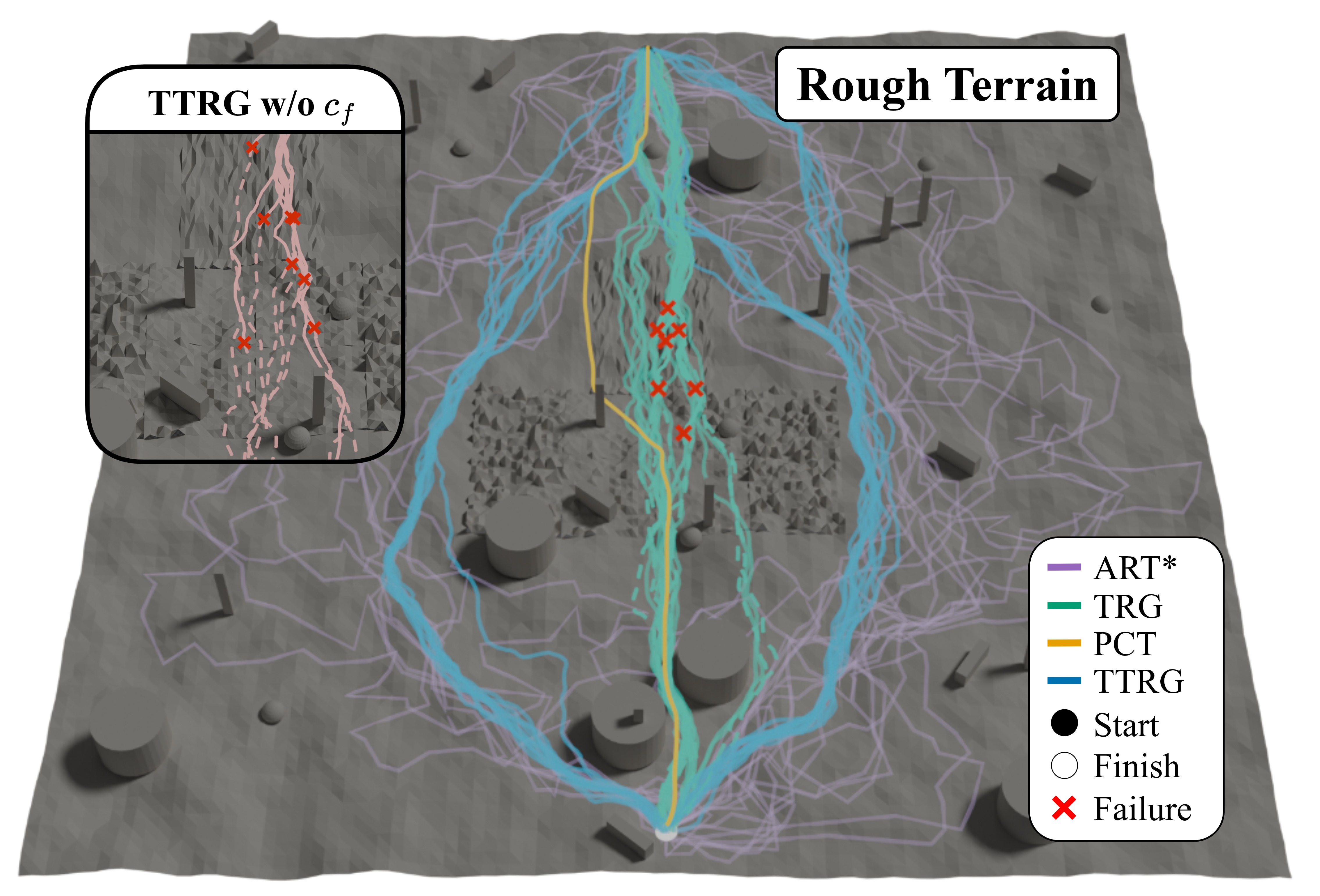}}
    \caption{\NEWFIG\rev{Comparison of ART*, TRG, PCT, and TTRG planners on the rough terrain map. For improved legibility, only 25\% of paths are drawn per planner. The box on the left shows the failure cases of TTRG without $c_f$, which occur in the center of the map, similar to TRG.}}
    \label{fig:rough_terrain_noise_free}
\end{figure}

\begin{figure}[!t]
    \centering
    \revfigbox{blue}{\includegraphics[trim={9cm 0cm 6cm 0cm}, clip, width=\linewidth]{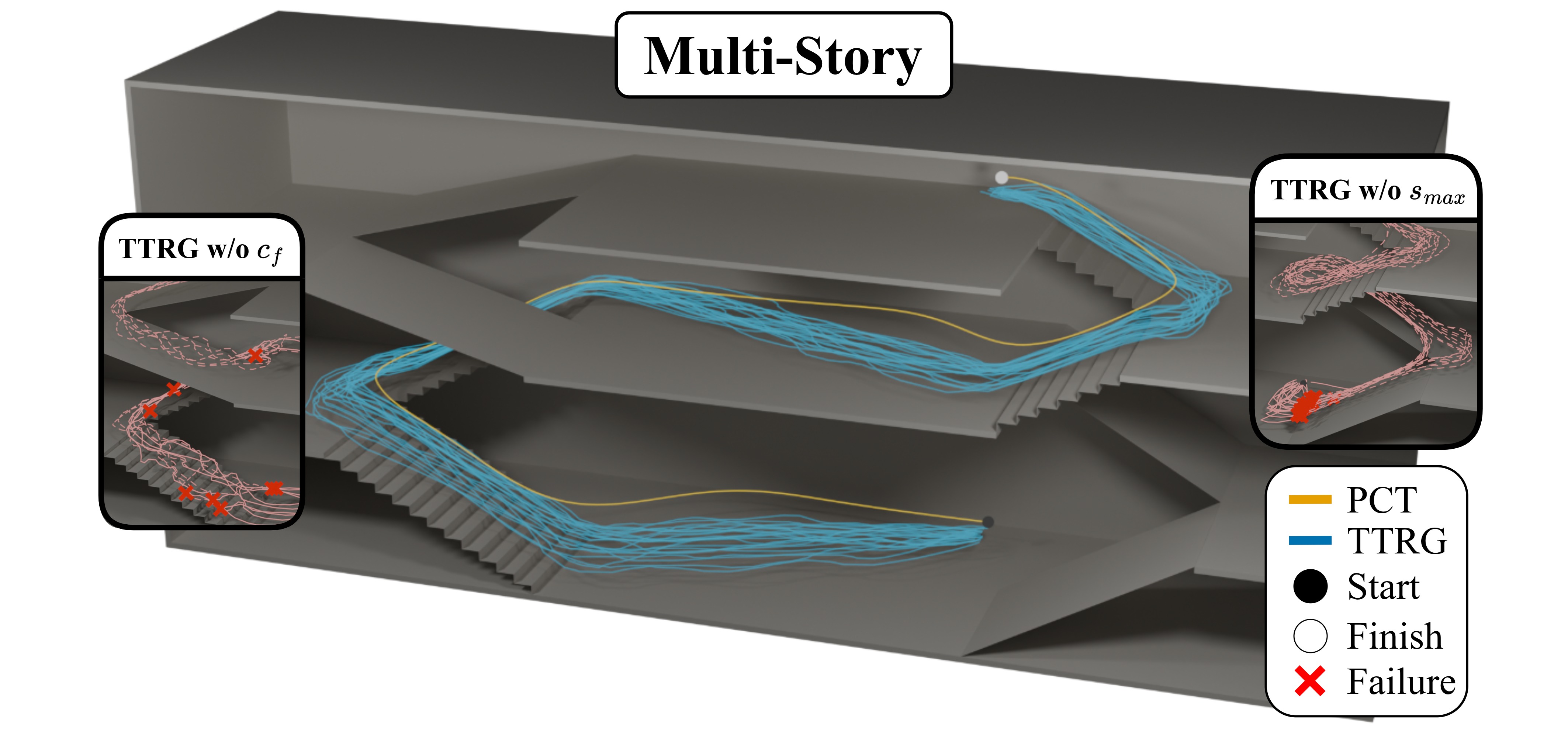}}
    \caption{\NEWFIG\rev{Comparison of PCT and TTRG on the multi-story map. For improved legibility, only 25\% of paths are drawn per planner. The box on the left shows the failure cases of TTRG without $c_f$ and the box on the right shows the failure cases of TTRG without $s_{max}$.}}
    \label{fig:new_levels_noise_free}
\end{figure}

% \begin{figure}[h]
%     \centering
%     \includegraphics[width=\linewidth]{figures/levels/planner_comparison.png}
%     \caption{Comparison of PCT and \gls{ttrg} on the Layered Levels map. The map colors indicate elevation, where white is low and black is high.}
%     \label{fig:levels_results}
% \end{figure}

% \ifdiff
% \begin{figure}[!t]
%     \centering
%     \revfigbox{red}{\includegraphics[width=0.6\linewidth]{figures/levels/planner_comparison.png}}
%     \\[2pt]{\footnotesize\DELFIG\color{red} Old Fig.~6 Comparison of PCT and \gls{ttrg} on the Layered Levels map. The map colors indicate elevation, where white is low and black is high.}
% \end{figure}
% \fi

\subsubsection{\revdel{\textbf{Dotted Plains}}\rev{\textbf{Rough Terrain}}}
Both ART* and \gls{pct} achieve a $97\%$ success rate, but while ART* plans long and meandering paths that avoid the hard-to-traverse terrain in the middle of the map, PCT finds a safe path through the rough section, resulting in the shortest path of all planners. \revdel{Like PCT, \gls{trg} tries to find safe routes through the center of the map, but is much less successful, achieving a success rate of only $63\%$.}\rev{Because TRG derives traversal cost from a PCA-fitted local plane, obstacles smaller than the fitting neighborhood can be averaged out. This leads TRG to plan paths through hazardous areas in the middle of the map, resulting in the worst performance of all tested planners at 63\%.} \revdel{By contrast, \gls{ttrg}'s explicit awareness of slope constraints as well as the introduced obstacle clearance cost mean that it mostly plans around the rough terrain and when it does plan through the center of the map, it generates paths that are more similar to those of PCT, which avoid the particularly hazardous section of the map in which \gls{trg} frequently fails. While this results in slightly longer travel times, \gls{ttrg} achieves a $95\%$ success rate, comparable to ART* and PCT.}\rev{By contrast, the additional obstacle clearance cost ($c_f$) of \gls{ttrg} causes it to mostly plan around the obstacles in the center of the map, thus incuring slightly longer path lengths than PCT but achieving a success rate of $99\%$. Without $c_f$ \gls{ttrg} achieves a success rates of $66\%$, similar to TRG, highlighting the importance of this cost term.} Thanks to operating on a lower resolution tomogram, compared to an elevation map, \gls{ttrg} also achieves a significantly shorter planning time than \gls{trg}. A visual overview of these results can be seen in \cref{fig:rough_terrain_noise_free}.

\ifdiff
\subsubsection{\color{red}\sout{\textbf{Pinch Point}}}
\fi
\revdel{On this map, all planners achieve a $100\%$ success rate, and the smaller size means that the total planning time of both \gls{trg} and \gls{ttrg} reduces significantly. In \cref{fig:pinch_point_results} we can see that all planners produce fairly similar paths, with the exception that both ART* and \gls{ttrg} occasionally choose the safer, but longer route across the widest bridge. It can also be seen that both planners try to stay further away from walls and edges, while \gls{trg} frequently leaves little margin when planning around , an undesirable behaviour for real world deployment where small inaccuracies in the robot's localization could make it collide with obstacles.}
\ifdiff
\subsubsection{\color{red}\sout{\textbf{Gradient Gauntlet}}}
\fi
\revdel{Similar to the Pinch Point map, Gradient Gauntlet is designed in such a say that the shortest path is the most difficult to traverse, and as can be seen in \cref{fig:gradient_gauntlet_results}, this proves fatal for both ART* and \gls{trg}. They both create path plans that go up the second steepest ramp, which is too steep for the robot to walk up. While occasionally ART* plans a path on the less steep ramp, \gls{trg} exclusively plans on the second steepest ramp, resulting in a $3\%$ and $0\%$ success rate, respectively. PCT and \gls{ttrg}, on the other hand, always create paths that go up a less steep ramp, which the robot is able to walk up, resulting in a $100\%$ success rate for both planners. These findings highlight the importance of explicitly considering a robot's maximum walkable slope in addition to the maximum step height.}
\ifdiff
\subsubsection{\color{red}\sout{\textbf{Layered Levels}}}
\fi
\revdel{Layered Levels tests the ability of planners to construct paths across multiple stories of a building. The reliance on 2.5D elevation maps prevents ART* and \gls{trg} from planning in such environments entirely, hence we only compare PCT and \gls{ttrg} on this map. PCT achieves a success rate of $100\%$, while the paths produced by \gls{ttrg} can only be traversed successfully $82\%$ of the time. All failure cases of \gls{ttrg} occur at the midpoint of the staircase when it produces paths that cut the corner too sharply.}

\subsubsection{\rev{\textbf{Multi-Story}}}
\rev{The multi-story map, shown in \cref{fig:new_levels_noise_free}, tests the ability of planners to construct paths across multiple stories of a building. The reliance on 2.5D elevation maps prevents ART* and \gls{trg} from planning in such environments entirely, hence we only compare PCT and \gls{ttrg} on this map. PCT achieves a success rate of $100\%$ while the paths produced by TTRG can be succesfully traversed $97\%$ of the time. The ablation of TTRG without the clearance cost $c_f$ and the explicit slope constraint $s_{max}$ shows that both components are essential to the success of TTRG. Without $c_f$ TTRG produces paths which are too close to the edge or cut corners causing the robot to get stuck or fall, resulting in the success rate droping to $58\%$. Without $s_{max}$ TTRG frequently plans paths up the steep ramp on the right stairwell, which the robot cannot traverse, leading to a success rate of only $31\%$.}

\revdel{In summary, the simulation results highlight that only planners capable of reasoning in full 3D and equipped with a comprehensive traversability model can reliably navigate diverse and complex environments. Overall, ART* is more successful than TRG, but suffers from extremely long panning times and, similar to TRG, fails to account for the admissible slope on Gradient Gauntlet. Due to their reliance on 2.5D elevation maps, both ART* and TRG are inherently incapable of planning in multi-story scenes like Layered Levels. While the PCT excels in speed on clean, simulated data, we will show in \cref{sec:results_noise} and \cref{sec:results_real_world} that it is highly susceptible to noise. TTRG provides a more robust solution for deployment using noisy point clouds that can be collected on board a robot.}

\subsection{Impact of Point Cloud Quality on Planning} \label{sec:results_noise}

\begin{table}[b]
\centering
\caption{\NEWTAB\rev{Success rate (\%) under sensor noise, mean over 100 seeds per
condition. $\rho$ = fraction of spurious points drawn uniformly over the
sensing volume; $\sigma$ = zero-mean Gaussian noise $\mathcal{N}(0,\sigma^2)$
applied per point.}}
\label{tab:noise}
\revfigbox{blue}{%
\ifdiff\color{blue}\fi
\renewcommand{\arraystretch}{1.1}
\footnotesize
\setlength{\tabcolsep}{3pt}
\begin{tabularx}{\linewidth}{@{}l CCC @{\hspace{8pt}} CCC@{}}
\toprule
& \multicolumn{3}{c@{\hspace{8pt}}}{\textbf{Rough terrain}}
& \multicolumn{3}{c@{}}{\textbf{Multi-story}} \\
\cmidrule(r){2-4}\cmidrule(l){5-7}
\textbf{Method}
& \makecell{$\rho$\\[-2pt]{\tiny 1\%}}
& \makecell{$\sigma$\\[-2pt]{\tiny 3\,cm}}
& \makecell{$\rho\!+\!\sigma$\\[-2pt]{\tiny 1\% \& \tiny 3\,cm}}
& \makecell{$\rho$\\[-2pt]{\tiny 1\%}}
& \makecell{$\sigma$\\[-2pt]{\tiny 3\,cm}}
& \makecell{$\rho\!+\!\sigma$\\[-2pt]{\tiny 1\% \& \tiny 3\,cm}} \\
\midrule
PCT           & 47 & 85 & 56 & 0 & 34 & 0 \\
\midrule
TTRG w/o $hb$ & \textbf{99} & \underline{98} & \underline{96} & \underline{18} & \textbf{84} & \underline{1} \\
TTRG          & \underline{98} & \textbf{99} & \textbf{100} & \textbf{93} & \underline{83} & \textbf{83} \\
\bottomrule
\end{tabularx}
}
\end{table}

\ifdiff
\begin{table}[h]
\centering
\revfigbox{red}{
\color{red}

\begin{adjustbox}{max width=\columnwidth}
% \label{tab:noise_robustness}
\begin{tabular}{l|c|c|c|c}
\toprule
\textbf{Noise Level} & no noise & $\sigma=0.01m$ & \textbf{$\sigma=0.025m$} & \textbf{$\sigma=0.05m$} \\
% Metric & SR [\%] & SR [\%] & SR [\%] & SR [\%] \\
\midrule
PCT & \textbf{100} & \textbf{100} & 10 & 0 \\
\gls{ttrg} & 82 & 90 & \textbf{90} & \textbf{100} \\
\bottomrule
\end{tabular}
\end{adjustbox}
}
\\[4pt]
\footnotesize\color{red}\textbf{[TABLE REMOVED]} Former Tab III: Impact of simulated sensor noise on path planning and execution on the simulated levels map. The scores on the non-zero noise levels are average success rates over 10 trials.
\end{table}
\fi

% \begin{figure}[t]
%     \centering
%     \includegraphics[width=\linewidth]{figures/noise/pct_vs_ttrg_noise_colorbar-fs8.png}
%     \caption{Example of a tomogram produced by PCT (left) on a simulated point cloud with zero-mean Gaussian noise with $\sigma=0.025$. Noisy points can create islands of untraversable terrain, and on narrower areas like the stairs, this can cause the navigable areas of the tomogram to become disjoint. Meanwhile, the robust graph construction allows \gls{ttrg} (right) to find a safe path (green line) on the same noisy point cloud.}
%     \label{fig:pct_noise_nr1}
% \end{figure}

% \ifdiff
% \begin{figure}[!t]
%     \centering
%     \revfigbox{red}{\includegraphics[width=0.6\linewidth]{figures/noise/pct_vs_ttrg_noise_colorbar-fs8.png}}
%     \\[2pt]{\footnotesize\DELFIG\color{red} Old Fig.~7 Example of a tomogram produced by PCT (left) on a simulated point cloud with zero-mean Gaussian noise with $\sigma=0.025$. Noisy points can create islands of untraversable terrain, and on narrower areas like the stairs, this can cause the navigable areas of the tomogram to become disjoint. Meanwhile, the robust graph construction allows \gls{ttrg} (right) to find a safe path (green line) on the same noisy point cloud.}
% \end{figure}
% \fi

\begin{figure}[t]
    \centering
    \revfigbox{blue}{\includegraphics[width=\linewidth]{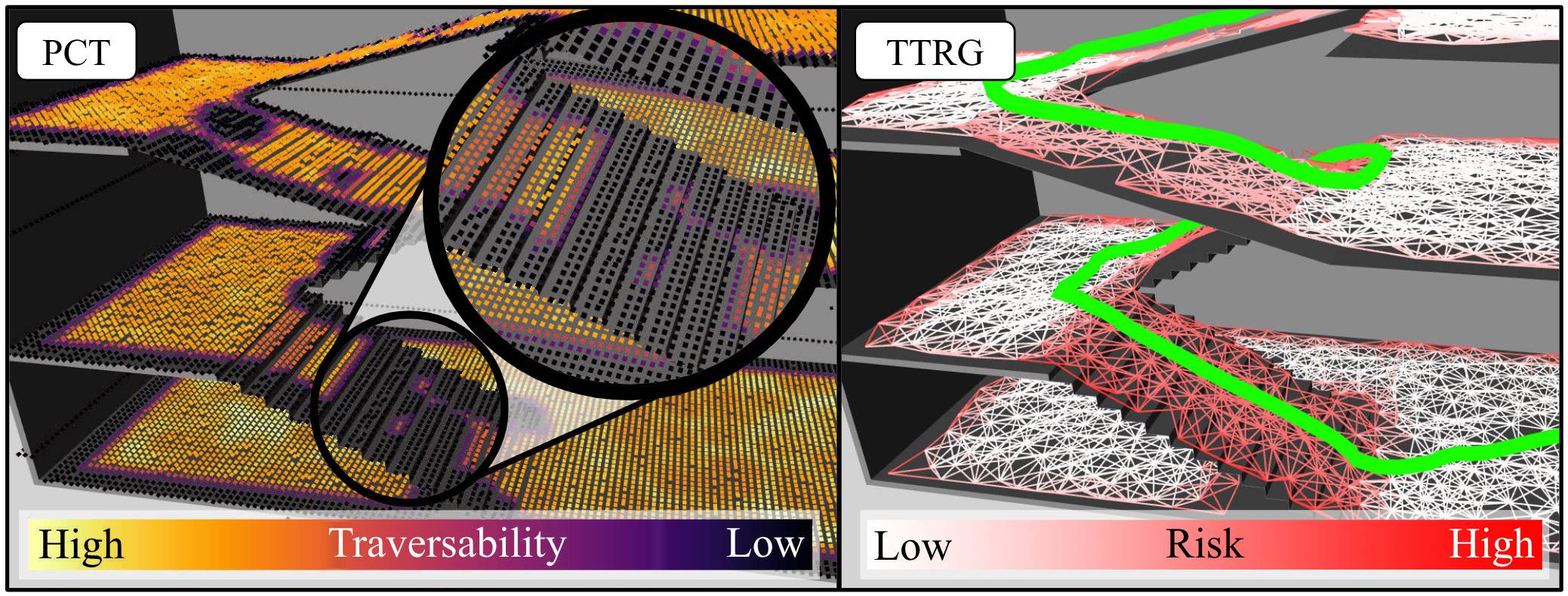}}
    \caption{\NEWFIG\rev{Example of a tomogram produced by PCT (left) on a simulated point cloud with zero-mean Gaussian noise with $\sigma=0.03$. Noisy points can create islands of untraversable terrain, and on narrower areas like the stairs, this can cause the navigable areas of the tomogram to become disjoint. Meanwhile, the robust graph construction allows \gls{ttrg} (right) to find a safe path (green line) on the same noisy point cloud.}}
    \label{fig:pct_noise_nr1}
\end{figure}

\begin{figure}[b]
    \centering
    \revfigbox{blue}{\includegraphics[width=\linewidth]{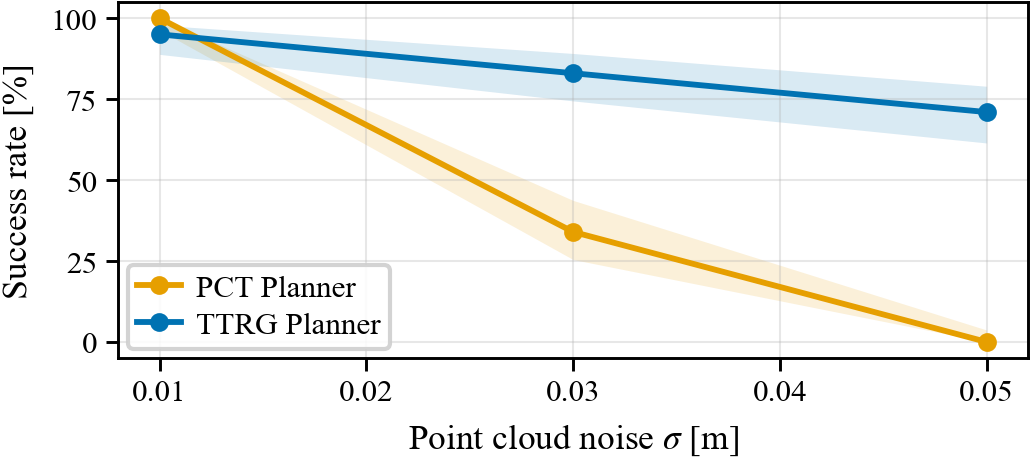}}
    \caption{\NEWFIG\rev{Effect of increasing levels of zero-mean Gaussian noise on the success rates of the PCT- and TTRG-planner. All experiments are conducted on the multi-story map seen in \cref{fig:new_levels_noise_free}.}}
    \label{fig:sr_vs_noise}
\end{figure}

\begin{figure*}[t]
    \centering
    \revfigbox{blue}{\includegraphics[width=\textwidth]{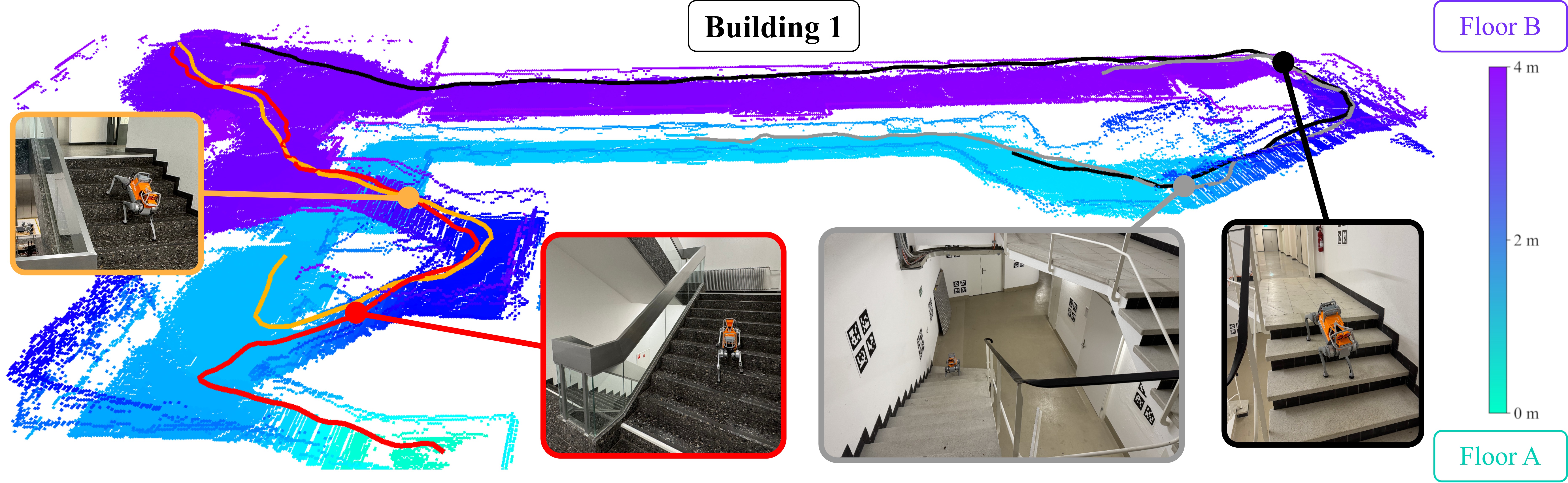}}
    \caption{\NEWFIG\rev{Visualization of the four tested paths in building 1. \textcolor{path1}{Path 1} descends the large staircase. \textcolor{path2}{Path 2} goes down and \textcolor{path3}{Path 3} goes up the narrower stairs on the right, and finally \textcolor{path4}{Path 4} goes up the larger stairs.}}
    \label{fig:etf_irl_4_paths}
\end{figure*}

\revdel{As shown in \cref{sec:sim_results}, \gls{pct} performs exceptionally well on noise-free, synthetic data. However, its search-based traversability assessment is highly sensitive to real-world imperfections. The results in \cref{tab:noise_robustness} show that even at moderate noise levels ($\sigma=0.025m)$ the ability of PCT to find a traversable path drops to $10\%$, and at $\sigma=0.05m$ it fails every time. While PCT can handle such levels of noise fairly well on flat ground, on areas like the stairs, which are narrower and generally harder to traverse, even small amounts of noise can cause the tomogram to become untraversable, as seen in \cref{fig:pct_noise_nr1}. Meanwhile, the modified \gls{trg} graph planning that is integrated in \gls{ttrg} is much less affected and achieves consistent success rates across the different noise levels.}

\rev{Real point clouds, especially those collected onboard a robot, can be very noisy due to shaky robot motion and sensor measurement inaccuracies. To highlight the superior robustness of the proposed \gls{ttrg}-planner to sensor noise compared to PCT \cite{yang2024pct}, the \gls{sota} multi-story planner, we repeat the experiments from \cref{sec:sim_results} under artificial noise perturbation. More specifically, we add point-wise zero-mean Gaussian noise (with $\sigma=0.03m$) as well as random outliers (with outlier probability $\rho=1\%$) to the point clouds. Furthermore, we conduct a zero-mean Gaussian noise sweep on the multi-story level with three noise levels ($\sigma=0.01m$, $\sigma=0.03m$, and $\sigma=0.05m$). All experiments are repeated 100 times with different random seeds.}

\rev{The results in \cref{sec:sim_results} show that \gls{pct} performs well on noise-free data, but its search-based traversability assessment is sensitive to imperfect point clouds. As
shown in \cref{tab:noise}, on rough terrain its success rate drops to $47\%$ under
outliers and to $85\%$ under Gaussian noise with $\sigma = 0.03\,\text{m}$. The
combined perturbation yields a slightly higher rate ($56\%$) than outliers alone;
we attribute this to Gaussian noise raising the traversal cost uniformly, which
makes the hazardous center of the map expensive enough that \gls{pct} plans around
it. The degradation is more severe on the multi-story map, where \gls{pct} reaches
$0\%$ under outliers and $34\%$ under Gaussian noise. While it tolerates such noise
on open, flat ground, narrow regions such as staircases become untraversable even
for small perturbations, disconnecting the navigable areas of the tomogram
(\cref{fig:pct_noise_nr1}).}

\rev{TTRG is largely unaffected on rough terrain, retaining $\geq 98\%$ success
across all noise conditions. Only on the multi-story map is a measurable effect
observed: perturbed stairwell geometry occasionally leads to paths that cut corners
too tightly, lowering the success rate to $83\%$ in the worst case. Removing the
histogram binning (hb) leaves performance under Gaussian noise virtually unchanged, as
expected, but reduces it to $18\%$ under outliers and to $1\%$ when both
perturbations are applied. Without hb, outliers corrupt the elevation estimate along
the ramp of the right stairwell such that it is no longer reconstructed as a
continuous incline, and the slope constraint therefore fails to reject it. As the
ramp forms the shortest connection between floors, the planner routes over it and
the robot is unable to complete the ascent.}

\rev{\Cref{fig:sr_vs_noise} reports a sweep of increasing Gaussian noise on the
multi-story map. \Gls{pct} degrades to $0\%$ at the highest noise level, whereas
TTRG maintains a success rate above $70\%$.}

\revdel{A qualitative comparison of \gls{pct} and \gls{ttrg} on the real-world point cloud obtained with onboard \gls{slam} is shown in \cref{fig:pct_vs_ttrg_tomogram}.
For \gls{pct}, the large noise prevents the detection of meaningful traversable regions, resulting in complete planning failure. This prevented \gls{pct} from being used in real-world experiments.
When using the proposed more robust tomogram construction method with histogram binning (PCT-hb), the traversability estimation is clearly improved, but planning is still not possible as much of the stairs remain untraversable, similar to the simulated experiment shown in \cref{fig:pct_noise_nr1}.
By contrast, \gls{ttrg} is able to create a continuous graph and produce path plans on the real-world noisy point cloud. The successful execution of the paths produced on the Livox-Mid360 map is shown in \cref{sec:results_real_world}.}

\ifdiff
\begin{table}[h]
\centering
\revfigbox{red}{%
\color{red}%
\centering
\begin{adjustbox}{max width=\linewidth}
\begin{tabular}{l|c|c|c|c}
\toprule
\textbf{Metric} & \textbf{Path 1} & \textbf{Path 2} & \textbf{Path 3} & \textbf{Path 4} \\
\midrule
Path Length (m) & 23.89 & 40.38 & 29.13 & 29.32 \\
Travel Time (s) & 60.36 & 106.54 & 85.68 & 60.79 \\
\bottomrule
\end{tabular}
\end{adjustbox}
}
\\[4pt]
{\footnotesize\color{red}\textbf{[TABLE REMOVED]} Former Tab.~IV: Metrics for executing four \gls{ttrg}-planner paths on the real system.}
\end{table}
\fi

\begin{table}[h]
\centering
\caption{\NEWTAB\rev{Metrics from executing six \gls{ttrg}-planner paths on the
real system, across two buildings.}}
\label{tab:real_results}
\revfigbox{blue}{%
\ifdiff\color{blue}\fi
\renewcommand{\arraystretch}{1.1}
\footnotesize
\setlength{\tabcolsep}{3pt}
\begin{tabularx}{\linewidth}{@{}l CCCC @{\hspace{8pt}} CC@{}}
\toprule
& \multicolumn{4}{c@{\hspace{8pt}}}{\textbf{Building 1}}
& \multicolumn{2}{c@{}}{\textbf{Building 2}} \\
\cmidrule(r){2-5}\cmidrule(l){6-7}
\textbf{Metric}
& \makecell{\textcolor{path1}{Path 1}}
& \makecell{\textcolor{path2}{Path 2}}
& \makecell{\textcolor{path3}{Path 3}}
& \makecell{\textcolor{path4}{Path 4}}
& \makecell{\textcolor{path5}{Path 5}}
& \makecell{\textcolor{path6}{Path 6}} \\
\midrule
Path Length (m) & 23.89 & 40.38 & 29.13 & 29.32 & 31.95 & 31.95 \\
Travel Time (s) & 60.36 & 106.54 & 85.68 & 60.79 & 59.5 & 53.78 \\
\bottomrule
\end{tabularx}
}
\end{table}

\subsection{Real-World Evaluation}
\label{sec:results_real_world}

\begin{figure}[!t]
    \centering
    \revfigbox{blue}{\includegraphics[width=0.85\linewidth]{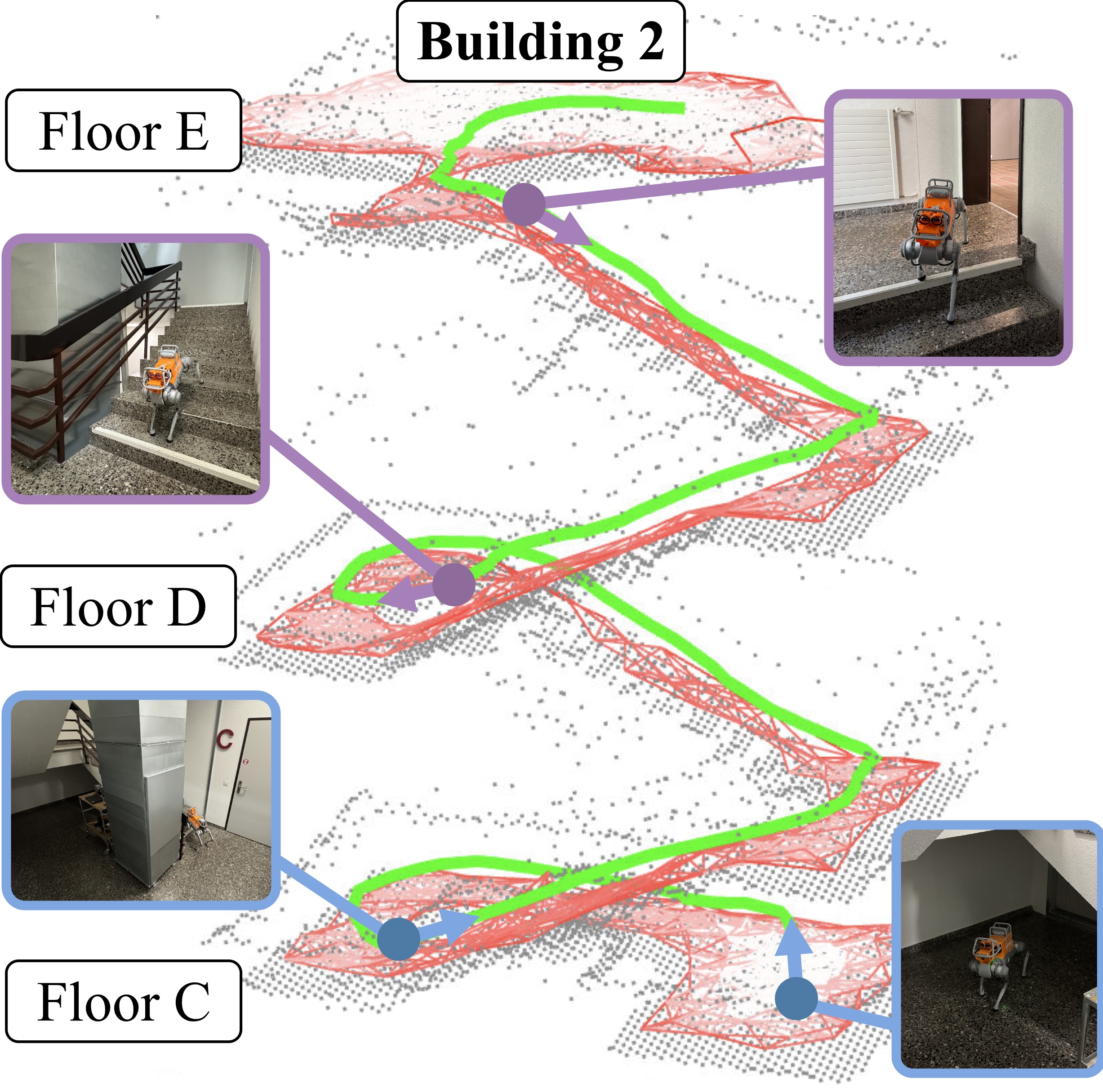}}
    \caption{\NEWFIG\rev{Illustration of the tomogram as well as the traversability graph produced by TTRG in a real stairwell across 3 floors. The robot is shown ascending (\textcolor{path5}{Path 5}) and descending (\textcolor{path6}{Path 6}) the planned trajectory (green).}}
    \label{fig:etz_irl}
\end{figure}

\rev{For the real-world experiments, we construct offline point-cloud maps of the test environment\rev{s} prior to planning. To explicitly demonstrate the \gls{ttrg}-planner's robustness to realistic sensor noise, we generate robot-sourced maps by teleoperating the quadruped through two different buildings (see \cref{fig:etf_irl_4_paths}, and \cref{fig:etz_irl}), relying solely on an onboard \gls{lidar} (Livox Mid-360) as well as the Go1's \gls{imu} and processing the data via Cartographer \cite{hess2016carto}, an off-the-shelf \gls{slam} system capable of multi-story mapping. This approach effectively simulates deployments in hazardous or human-restricted environments, such as disaster response in collapsed structures, where relying on human-gathered survey data is infeasible and the system must depend entirely on the robot's own perception.}

\begin{figure}[h]
    \centering
    \revfigbox{blue}{\includegraphics[width=\linewidth]{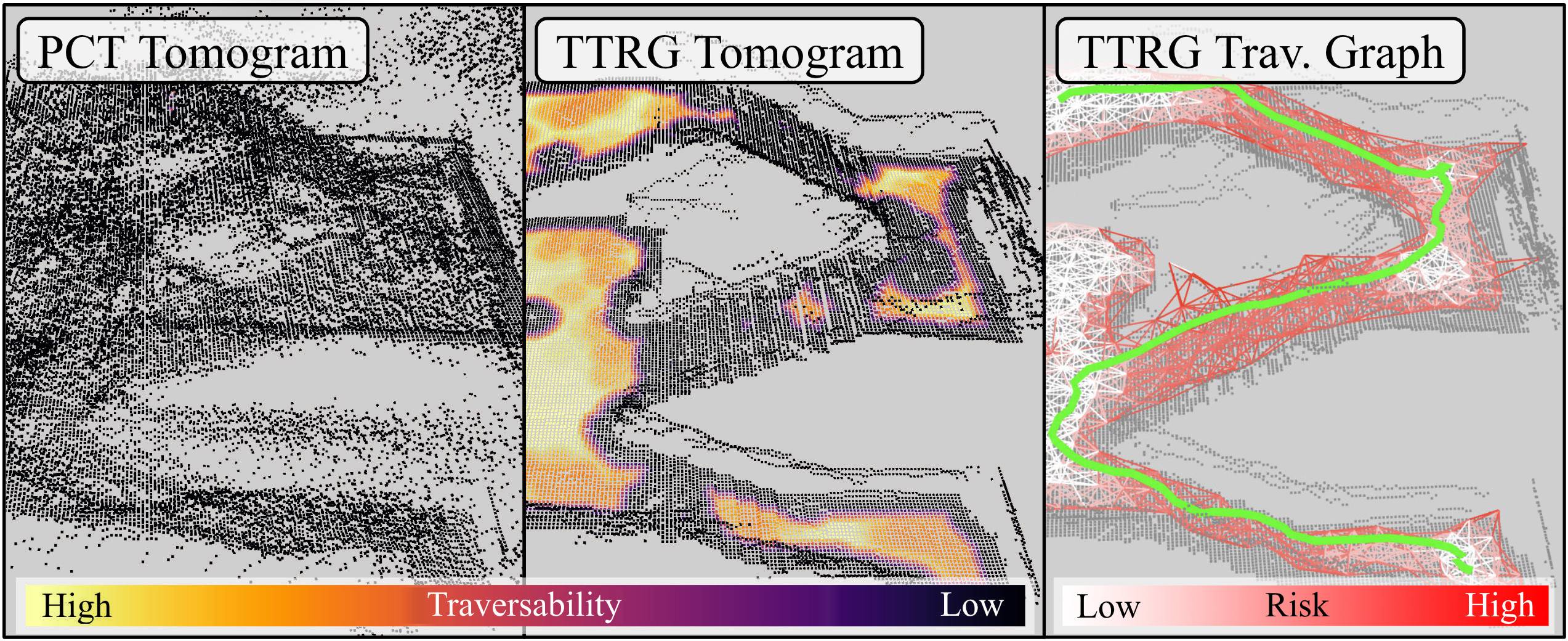}}
    \caption{\NEWFIG\rev{Visualization of the tomograms generated by PCT (left) and TTRG (middle), as well as the traversal graph built ontop of the tomogram by TTRG (right) from a point cloud obtained using onboard SLAM in real-world experiments. This example highlights the need for building a traverasbility graph ontop of the tomogram as the treversability estimation on the raw tomogram is too susceptible to noise.}}
    \label{fig:pct_vs_ttrg_tomogram}
\end{figure}

\revdel{\Cref{fig:4_paths} shows a top-down view of the Livox-Mid360 point cloud, which covers two floors of an office building that are connected by two staircases. We let \gls{ttrg} create 4 different plans in this map, two for each stairwell, one going up and one going down. The paths created by \gls{ttrg} are also visualized in \cref{fig:4_paths}. 
Execution of these paths on a Unitree Go1 robot confirmed successful completion of all paths on the first attempt. While localization drift and path follower lookahead occasionally caused small deviations and corner-cutting, \gls{ttrg}'s clearance-aware planning prevented collisions and favored safer routes, contributing to its robust real-world performance. Additional metrics for each path traversal are shown in \cref{tab:real_results}.}
\rev{\Cref{fig:etf_irl_4_paths} shows the Livox-Mid360 point cloud which was collected in building 1, covering two floors connected by a staircase on either end. Four paths were successfully planned and executed in this building, one path going up and one going down each staircase. In \cref{fig:pct_vs_ttrg_tomogram} we show a closer view of the staircase on the left in building 1 to compare the tomograms generated by PCT and TTRG as well as the traversability graph which TTRG builds ontop of the tomogram. As this figure shows, the tomogram generated by PCT is marked entirely as untraversable (purple), rendering PCT unusable for this real-world experiment. Furthermore, it can also be seen that while the tomogram generated by TTRG is much cleaner thanks to the histogram binning there are still many regions which are marked untraversable, especially on the stairs, highlighting the need for building a traversability graph ontop of the tomogram (as shown on the right) to plan paths.}
\rev{A further real-world test is conducted in a second building shown in \cref{fig:etz_irl}. In this experiment a path is planned across three floors.The robot successfully traverses this path going up and down. Additional metrics for each path traversal are shown in \cref{tab:real_results}.}

% \ifdiff
% \begin{figure}[!t]
%     \centering
%     \revfigbox{red}{\includegraphics[width=0.6\linewidth]{figures/slam/pct_vs_pct-hb_vs_ttrg_old.png}}
%     \\[2pt]{\footnotesize\DELFIG\color{red} Old Fig.~8 Visualization of the original PCT (left), PCT-hb with our proposed histogram-based method (middle), and TTRG (right) on a subsection of the point cloud obtained from onboard SLAM used in the real-world experiments, with the same color coding from \cref{fig:pct_noise_nr1}.}
% \end{figure}
% \fi

% \ifdiff
% \begin{figure}[!t]
%     \centering
%     \revfigbox{red}{\includegraphics[width=0.6\linewidth]{figures/4_paths_small_resize.png}}
%     \\[2pt]{\footnotesize\DELFIG\color{red} Former Fig.~9: Visualization of the four tested paths in the building. Path 1, colored in orange, descends the large staircase. Path 2, colored in black, goes down the smaller staircase, Path 3, colored in grey, goes up the smaller stairs, and Path 4, colored in red, goes up the larger stairs. In the small picture in the bottom part of the figure, the robot is shown climbing the larger stairs during the execution of path 4.}
% \end{figure}
% \fi

\section{Conclusion}
We introduced the \gls{ttrg}-planner, a sampling-based global planner that enables multi-story robot navigation directly from 3D point clouds. By integrating traversal risk graphs into a point cloud tomography framework, \gls{ttrg} can plan in multi-story 3D environments using noisy point clouds from onboard \gls{slam} systems. Extensive validation shows that \gls{ttrg} matches \gls{sota} performance in noise-free environments, achieving success rates of \revdel{80-100\%}\rev{$\geq97\%$}, and crucially, is able to maintain \revdel{this performance}\rev{high success rates} when applied to artificially noisy, as well as real-world, \gls{slam}-generated maps where the baseline method achieves 0\% success rate. Currently, \gls{ttrg} operates on static point clouds generated before planning. In future work, we plan to extend this approach to interface with online \gls{slam} systems, enabling dynamic replanning based on local map updates.

\bibliographystyle{IEEEtran}
\bibliography{main}

\end{document}